%% file: camera_ready.tex
\documentclass{article}
\usepackage{iclr2027_conference,times}
\usepackage{amsmath,amsfonts}
\usepackage{algorithmic}
\usepackage{algorithm}

\usepackage{xcolor}

\usepackage{textcomp}

\usepackage{makecell}
\input{math_commands.tex}

\usepackage[hidelinks]{hyperref}

\usepackage{url}
\usepackage{verbatim}
\usepackage[utf8]{inputenc}
\usepackage{tikz}
\usepackage[export]{adjustbox}
\usepackage{threeparttable} 
\newcommand{\qualcell}[2]{%
  \begin{minipage}{0.162\textwidth}
    \centering
    \includegraphics[width=\linewidth]{#1/#2.png}
  \end{minipage}
}
\usepackage{array}

\newcolumntype{C}[1]{%
  >{\centering\arraybackslash}m{#1}%
}
\usepackage[percent]{overpic} 
\usepackage{graphicx}

\usepackage{booktabs}
\usepackage{multirow}
\usepackage{pifont}

\usepackage{colortbl}

\begin{document}

\title{Conditional Residual Decomposition for \\ Distributed Image Compression}

\author{Guojun Xu, Yaning Xie, Mingyang Zhang,
Tangzhi Teng, \\
\textbf{Jianwen Xiang, Yanchao Yang,
Junwei Zhou\thanks{Corresponding author.}} \\
Wuhan University of Technology, Wuhan, China \\
\texttt{guojunxu@whut.edu.cn, junweizhou@msn.cn}
}

\iclrfinalcopy

\maketitle

\begin{abstract}
In distributed image compression (DIC), the compressed target representation and decoder-only side information (SI) jointly determine the reconstruction. However, existing DIC methods do not explicitly characterize the residual that remains after the compressed target representation and SI have both been used. As a result, they do not distinguish the content that can be inferred from SI from the remaining residual that cannot be determined by the available conditions, motivating generative modeling. To achieve this separation, we apply a conditional-expectation projection to the residual left by the compressed target representation, isolating the component predictable from SI from an orthogonal remainder after joint decoding. This orthogonal decomposition yields a variance partition in which the explained fraction defines SI reliability, while the remaining variance determines the minimum MSE of deterministic reconstruction. Building on this decomposition, we propose a DIC method with Conditional Residual Decomposition (CRDIC), which estimates how much the utilized SI reduces the residual left by the compressed target representation and converts this reduction into a spatial estimate of the residual remaining after joint decoding. The deterministic branch uses the SI-predictable residual component to refine the conditional reconstruction, while a stochastic branch models the remaining residual with an amplitude determined by its estimated scale. An antithetic odd projection further suppresses noise-independent corrections in the stochastic branch. Experiments on KITTI Stereo, Cityscapes, and InStereo2K demonstrate superior reconstruction fidelity and perceptual quality across multiple bitrates.
\end{abstract}

\section{Introduction}

Multi-camera systems used for autonomous driving, three-dimensional perception, and distributed sensing continuously produce correlated image streams~\citep{kitti2012,camera}. Transmitting every view independently repeats shared scene information and increases the communication load. Distributed image compression (DIC) addresses this setting by encoding a target image independently and reconstructing it with correlated side information (SI) already available at the decoder \citep{ndic,atn}. It follows the separate-encoding and joint-decoding principles of distributed source coding~\citep{ref13,ref14}.

\begin{figure}[t]
    \centering
    \includegraphics[width=0.99\columnwidth]{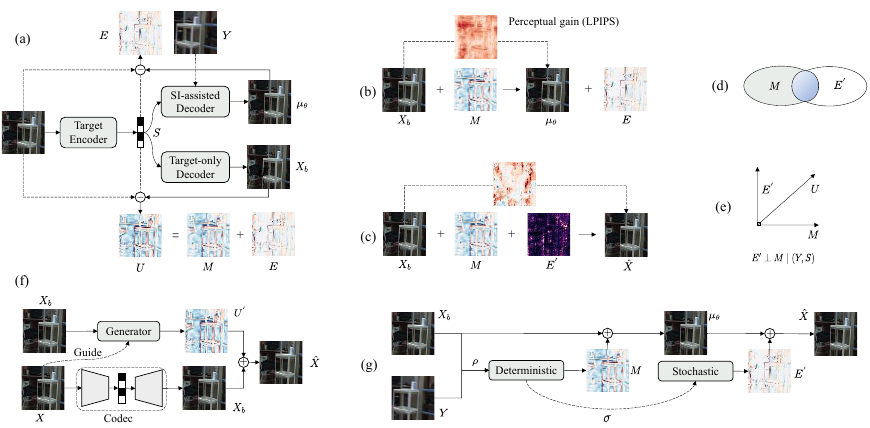}
    \caption{
    Conditional residual decomposition in DIC.
    (a) The target representation leaves the residual $U$, which is decomposed as $U=M+E$ after SI-assisted deterministic reconstruction.
    (b) The deterministic path incorporates $M$ while $E$ remains unresolved.
    (c) Stochastic reconstruction models the remaining variation through $E'$.
    (d) Unconstrained stochastic correction may overlap with deterministically recoverable content.
    (e) The proposed decomposition separates the deterministic component from the orthogonal residual modeled stochastically.
    (f) Generic residual generation refines a target-only reconstruction by predicting a residual correction $U'$ conditioned on the available compressed representation.
    (g) The proposed CRDIC framework explicitly estimates the SI-supported residual component $M$ and SI reliability $\rho$, which determines the remaining scale $\sigma_c$ for stochastic restoration.}
    \label{fig:motivation}
\end{figure}

The key objective of DIC is to use decoder-only SI to recover target information that is not retained in the transmitted representation. Accordingly, existing deterministic DIC methods focus on extracting and aligning correlated information from SI to complement the decoded target representation~\citep{ndic,atn,msfdpm}. For a given transmitted representation, the missing target information can be viewed as a reconstruction residual that cannot be inferred from the bitstream alone. As illustrated in Fig.~\ref{fig:motivation}(a) and (b), decoder-only SI can further explain part of this residual $U$, while a remaining component $E$ persists after joint decoding. This residual partition determines both the contribution of SI to deterministic reconstruction and the uncertainty that remains after the available conditions have been used. As shown in Fig.~\ref{fig:motivation}(b), this remaining uncertainty reflects not only pixel-level reconstruction error, but also potential perceptual gain.

Generative image compression methods employ learned priors to reconstruct plausible details that are weakly constrained by the compressed representations, providing improved perceptual quality at extremely low bitrates~\citep{mric,tip2,tip3}. However, perceptually plausible reconstruction does not necessarily preserve fidelity to a particular source realization, as characterized by the perception-distortion (P-D) trade-off~\citep{pd3}. Several studies have therefore introduced constrained generation~\citep{tip1,tip2}. Residual-generation methods in single-image compression improve perceptual quality by refining a base reconstruction with a learned residual \citep{residual,residual1}.

In DIC, the reconstruction problem differs because correlated side information (SI) is available at the decoder. Beyond the information retained in the target bitstream, SI can further recover part of the target-only reconstruction residual. Existing generative DIC methods~\citep{codic,mdic} exploit SI to guide reconstruction, but do not explicitly distinguish the residual predictable from SI from the uncertainty remaining after joint decoding. As illustrated in Fig.~\ref{fig:motivation}(c) and (d), directly applying stochastic residual generation without distinguishing the contribution of SI may modify content already supported by the available conditions. Distinguishing the condition-supported residual from the remaining stochastic uncertainty is therefore necessary to preserve reconstruction fidelity while modeling unresolved image details.

To address this problem, we formulate DIC through a conditional residual decomposition. Given the transmitted representation, the target-only MMSE residual is decomposed by conditional expectation into an SI-predictable component and an orthogonal remainder, as illustrated in Fig.~\ref{fig:motivation}(a) and (e). Unlike conventional residual generation in single-image compression, which directly models the residual left by a base reconstruction, our decomposition distinguishes the part recoverable from decoder-only SI from the remaining uncertainty, as illustrated in Fig.~\ref{fig:motivation}(f) and (g). The resulting variance decomposition defines SI reliability $\rho$ by the fraction of target-only residual variance explained by SI and characterizes the uncertainty remaining after joint decoding. Guided by this relationship, CRDIC estimates spatial SI reliability to guide deterministic reconstruction and uses it to determine the remaining residual scale $\sigma_c$, which constrains stochastic reconstruction. The amount of stochastic residual restoration can then be adjusted to control the P-D trade-off.

Based on this decomposition, we develop Conditional Residual Decomposition for DIC (CRDIC), which assigns the SI-predictable component to deterministic reconstruction and the remaining residual to stochastic modeling. Multi-scale correspondence and gated fusion incorporate SI into the conditional mean, while the estimated reliability determines the remaining residual scale.
The stochastic branch is constrained by this scale, and an antithetic odd projection suppresses noise-independent shifts of the conditional mean. The amount of stochastic residual restoration can be continuously adjusted at inference without retraining.

The main contributions are summarized as follows:
\begin{itemize}
\item We formulate a conditional residual decomposition for DIC that separates the target-only residual into an SI-predictable component and an orthogonal remainder, linking SI reliability to deterministic reconstruction error and remaining uncertainty.

\item Based on this decomposition, we develop a Conditional Residual Decomposition strategy for DIC (CRDIC), which assigns the SI-supported component to deterministic reconstruction and models the remaining residual with reliability-controlled stochastic reconstruction.

\item Experiments on KITTI Stereo, Cityscapes, and InStereo2K validate the proposed decomposition and demonstrate superior reconstruction performance across multiple bitrates.

\end{itemize}

\section{Related Work}\label{relatework}

\subsection{Distributed Image Compression}

Distributed source coding enables separate encoding and joint decoding of correlated sources. Slepian--Wolf established the lossless setting~\citep{ref13}, while Wyner--Ziv extended it to lossy coding with decoder-only SI~\citep{ref14}. Learning-based DIC follows this principle by encoding the target independently and exploiting decoder-only SI.

Existing methods primarily improve how SI contributes to target reconstruction. DSIN~\citep{dsin} extracts correlated features from the reference image, while NDIC~\citep{ndic} separates common and source-specific information to facilitate joint decoding. ATN~\citep{atn} introduces cross-attention to align the decoded target representation with SI, and MSFDPM~\citep{msfdpm} further addresses spatial displacement through multi-scale patch matching.  NDSC~\citep{ndsc} formulates neural distributed source coding with discrete latent representations. LDMIC \citep{ldmic} employs a symmetric multi-view DIC paradigm with a joint
context module. Related stereo codecs, including SASIC~\citep{sasic}, ECSIC~\citep{ecsic}, BiSIC~\citep{bisic}, and CAMSIC~\citep{camsic}, also exploit inter-image correlation. More recently, SDiD~\citep{sdid} introduces a shared diffusion prior for perceptual stereo image reconstruction. These approaches improve the use of correlated information, but do not explicitly separate the residual predictable from SI from the uncertainty remaining after joint reconstruction.

\subsection{Generative Image Compression}

Generative image compression replaces deterministic reconstruction with a conditional distribution. Invertible generative models~\citep{tcsvt1}, conditional generators~\citep{mric}, and diffusion-based approaches~\citep{diffeic,tip4,iclr3} use stochastic reconstruction to represent image details that are not uniquely determined by the compressed representation.

By avoiding a single conditional-mean solution and restoring local image statistics, these methods can reduce the over-smoothing commonly observed at extremely low bitrates. Recent generative DIC methods~\citep{codic,mdic} further incorporate decoder-side correlated information to constrain the generated reconstruction.

Despite this progress, stochastic reconstruction is generally optimized through perceptual and distributional objectives without explicitly separating condition-supported content from the residual uncertainty after joint decoding. In DIC, this residual depends directly on the correlation between the target and SI, making its explicit characterization important for stochastic reconstruction.

\subsection{Conditional Perception-Distortion Reconstruction}

Blau and Michaeli formalized the perception-distortion trade-off and connected it to lossy compression through the rate-distortion-perception (R-D-P) formulation~\citep{ref2}. ~\citet{chen2022rate} further investigated the role of randomness in R-D-P coding and characterized conditions under which deterministic codes are sufficient. For Gaussian vector sources, \citet{D} derived the R-D-P trade-off under distributional perception constraints. 

SI further extends R-D-P analysis to correlated reconstruction settings.~\citet{A} considered shared SI and common randomness, while~\citet{hamdi2023rate} studied decoder-only SI under a perfect-realism constraint. In contrast to these information-theoretic proposals, our work characterizes how SI partitions the target residual into deterministic and stochastic components.

\section{Methodology}\label{method}
\subsection{Problem Formulation}\label{problem}

Let $X\in[0,1]^{H\times W\times 3}$ denote the target image and $Y$ a
correlated side image. The target encoder observes only $X$ and produces a transmitted representation $T$ with expected bitrate $R$. At the decoder, an SI representation $S=h_y(Y)$ is extracted from $Y$, and the reconstruction is 
\begin{equation}
\hat X\sim p_\theta(\hat X\mid T,S).
\label{eq:problem}
\end{equation}

We characterize reconstruction uncertainty through the conditional residual. With only $T$, this residual is the MMSE error unexplained by the transmitted representation. After incorporating $S$, part of it becomes predictable from $(T,S)$, while the remainder persists after joint conditioning.

\subsection{Conditional Residual Decomposition}\label{dic_theory}

\subsubsection{Target-only Reconstruction Residual}

Given $T$, the MMSE reconstruction and its residual are
\begin{equation}
m_T=\mathbb E[X\mid T],\qquad
U=X-m_T,
\end{equation}
with
\begin{equation}
V_T
=\mathbb E[U^2\mid T]
=\operatorname{Var}(X\mid T).
\label{eq:rate_residual_variance}
\end{equation}
where $V_T$ denotes the residual variance left by the transmitted representation. Because the information retained in $T$ depends on the bitrate $R$, $V_T$ can also vary with $R$.

\subsubsection{Residual Reduction by Side Information}

Conditioning further on $S$ decomposes $U$ as
\begin{equation}
\begin{aligned}
M
&=\mathbb E[U\mid T,S]
=\mathbb E[X\mid T,S]-\mathbb E[X\mid T],\\
E
&=U-M
=X-\mathbb E[X\mid T,S],
\end{aligned}
\label{eq:residual_decomposition}
\end{equation}
where $M$ is the residual component predictable from SI, while $E$ remains after joint conditioning. Since $\mathbb E[E\mid T,S]=0$ and $M$ is determined by $(T,S)$,
\begin{equation}
\mathbb E[ME\mid T]
=
\mathbb E\!\left[
M\,\mathbb E[E\mid T,S]\mid T
\right]
=0.
\label{eq:conditional_orthogonality}
\end{equation}

The resulting orthogonality gives
\begin{equation}
\begin{aligned}
V_S=\mathbb E[M^2\mid T],\ 
V_{T,S}
&=\mathbb E[E^2\mid T]
=\mathbb E\left[
\operatorname{Var}(X\mid T,S)\mid T
\right],\ 
V_T=V_S+V_{T,S}.
\end{aligned}
\label{eq:variance_decomposition}
\end{equation}
Therefore, $V_S$ is the residual variance explained by SI and $V_{T,S}$ is the variance remaining after joint conditioning. We define SI reliability as
\begin{equation}
\rho^2
=
\frac{V_S}{V_T}
=
1-\frac{V_{T,S}}{V_T},
\qquad
0\leq\rho\leq1.
\label{eq:rho_definition}
\end{equation}
where $\rho^2$ measures the fraction of the target-only residual variance reduced by SI.

\subsubsection{Remaining Residual and Deterministic Reconstruction}

After incorporating SI, the conditional mean is
\begin{equation}
\mu
=
m_T+M
=
\mathbb E[X\mid T,S].
\label{eq:conditional_mmse}
\end{equation}
Its expected squared error at fixed $T$ is
\begin{equation}
D_{\rm det}^{*}
=
\mathbb E[(X-\mu)^2\mid T]
=
V_{T,S}
=
(1-\rho^2)V_T.
\label{eq:deterministic_error}
\end{equation}

Thus, the remaining variance determines both the deterministic reconstruction error and the residual scale to be modeled stochastically.

\subsubsection{Controlled Stochastic Reconstruction}

To model the remaining residual, let $E'$ be a conditionally independent sample from the distribution of $E$ given $(T,S)$. We define
\begin{equation}
\hat X
=
\mu+qE'
=
m_T+M+qE',
\qquad q\in[0,1],
\label{eq:stochastic_model}
\end{equation}
where $q^2$ controls the fraction of remaining residual variance restored by
the stochastic sample. At $q=0$, $\hat X=\mu$, while $q=1$ recovers the
conditional residual distribution under the ideal model.

Let $\hat U=\hat X-m_T$. Using the orthogonality above and the conditional
statistics of $E'$, the reconstructed residual satisfies
\begin{equation}
\beta^2
\mathrel{\mathop:}=
\frac{\mathbb E[\hat U^2\mid T]}{V_T}
=
\rho^2+q^2(1-\rho^2),
\label{eq:beta_definition}
\end{equation}
where $\beta\in[\rho,1]$ is the standard-deviation ratio between $\hat U$
and the target-only residual $U$. Since $X-\hat X=E-qE'$,
\begin{equation}
D(\rho,q)
=
(1+q^2)V_{T,S}
=
D_{\rm det}^{*}+q^2V_{T,S}.
\label{eq:stochastic_distortion}
\end{equation}

We control this restoration by
\begin{equation}
\beta(\rho,\tau)
=
\rho+\tau(1-\rho),
\qquad \tau\in[0,1],
\label{eq:beta_tau}
\end{equation}
which, together with Eq.~(\ref{eq:beta_definition}), gives
\begin{equation}
q^2(\rho,\tau)
=
\frac{\beta^2-\rho^2}{1-\rho^2}
=
\frac{\tau[2\rho+\tau(1-\rho)]}{1+\rho}.
\label{eq:beta_noise_link}
\end{equation}

Thus, $\tau=0$ gives deterministic reconstruction and $\tau=1$ restores the
full remaining residual variance under the model calibration.

\subsection{The proposed CRDIC framework}
\subsubsection{Overview}
\IfFileExists{figure_new/model.pdf}{
\begin{figure}[t]
    \centering
    \includegraphics[width=0.99\textwidth]{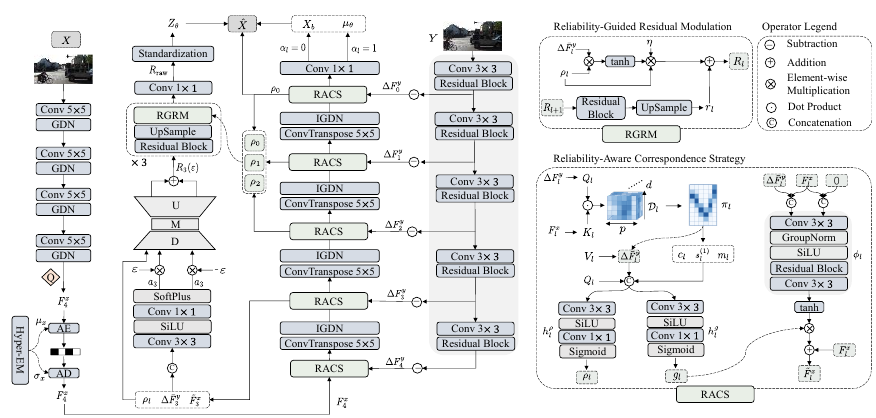}
\caption{
Overall architecture of CRDIC. The target branch produces $X_b$ and
multi-scale features from the transmitted representation. Decoder-only SI is aligned and fused through the Reliability-Aware Correspondence Strategy (RACS), which also estimates reliability $\rho_l$ for the deterministic reconstruction. The resulting reliability determines the remaining residual
scale $\sigma_c$. Reliability-Guided Residual Modulation (RGRM) then models the stochastic residual, whose amplitude is controlled by
$q(\rho_0,\tau)\sigma_c$ to produce $\hat X$.
}
\label{model}
\end{figure}}

As shown in Fig.~\ref{model}, CRDIC implements the conditional residual decomposition through deterministic and stochastic reconstruction. The target codec first produces the base reconstruction $X_b$ and multi-scale target features from the transmitted representation. Decoder-only SI is then aligned with the target features to estimate the SI-supported correction and its reliability. The resulting deterministic reconstruction $\mu_\theta$ approximates the conditional mean, while the estimated reliability determines the scale of the residual that remains for stochastic reconstruction. The
stochastic branch models this residual and produces the final reconstruction $\hat X$. Network details are provided in the Appendix.

\subsubsection{SI-assisted Deterministic Reconstruction}

The target codec follows a mean-scale hyperprior and produces a base
reconstruction $X_b$ together with multi-scale features
$\{F_l^x\}_{l=0}^{L-1}$. Since $X_b$ depends only on the transmitted representation, it corresponds to the target-only estimate $m_T$ in
Sec.~\ref{dic_theory}.

Given decoder-only SI $Y$, the side encoder extracts multi-scale features, which are aligned with the target features by the Reliability-Aware Correspondence Strategy (RACS). RACS estimates the correspondence and predicts a spatial fusion gate $g_l$ and reliability map $\rho_l$. The
aligned SI features are incorporated into the target decoder, yielding
\begin{equation}
\mu_\theta
=
X_b+g_0\odot\Delta_\mu ,
\label{eq:conditional_mean}
\end{equation}
where $\Delta_\mu$ denotes the SI-induced correction. Therefore, $g_0\odot\Delta_\mu$ corresponds to the predictable residual component
$M$, and $\mu_\theta$ approximates $\mathbb E[X\mid T,S]$.

The reliability target follows the residual reduction in
Eq.~(\ref{eq:rho_definition}). Let
$D^b=\mathcal A(\|X-X_b\|_2^2/3)$ and
$D^c=\mathcal A(\|X-\mu_\theta\|_2^2/3)$ denote locally averaged
reconstruction errors. We define:
\begin{equation}
\begin{aligned}
\rho^*(p)
&=
\sqrt{
\left[
\frac{D^b(p)-D^c(p)}
     {D^b(p)+\epsilon_0}
\right]_+},
\end{aligned}
\label{eq:rho_supervision}
\end{equation}
\begin{equation}
\begin{aligned}
\mathcal L_\rho
&=
\frac{1}{L}\sum_{l=0}^{L-1}
\left\|
\rho_l-
\operatorname{sg}\!\left[\mathcal R_l(\rho^*)\right]
\right\|_2^2 ,
\end{aligned}
\label{eq:rho_supervision_loss}
\end{equation}
where $\mathcal R_l$ resizes $\rho^*$ to the $l$-th feature scale and $\operatorname{sg}[\cdot]$ denotes stop-gradient. Ground truth is used only to construct $\rho^*$ during training, while $\rho_l$ is predicted from decoder-available features at inference. Details of RACS and multi-scale fusion are provided in the Appendix.

\subsubsection{Remaining Residual Reconstruction}

After obtaining $\mu_\theta$, we estimate the scale of the remaining residual.
A target-only reference scale $\sigma_0=h_\sigma(X_b)$ is first predicted
from the base reconstruction. Following Eq.~(\ref{eq:deterministic_error}),
we define
\begin{equation}
\sigma_c
=
\sigma_0\sqrt{1-\rho_0^2},
\label{eq:conditional_scale}
\end{equation}
so that stronger SI reliability reduces the residual scale available for
stochastic reconstruction. During training, $\sigma_c$ is calibrated to the
residual $r_c=X-\mu_\theta$ using a Gaussian negative log-likelihood:
\begin{equation}
\mathcal L_{\rm NLL}=
\frac{1}{2}
\mathbb E
\left[
\log(\sigma_c^2)
+
\frac{r_c^2}{\sigma_c^2}
\right],
\label{eq:conditional_nll}
\end{equation}

The stochastic branch models the residual structure around the fixed
deterministic reconstruction. To avoid a noise-independent shift of
$\mu_\theta$, we retain the odd component of the stochastic mapping using
antithetic noise:
\begin{equation}
R(\varepsilon)
=
\frac{1}{2}
\left[
h_s(\varepsilon)-h_s(-\varepsilon)
\right],
\label{eq:antithetic}
\end{equation}
which gives
$\mathbb E_\varepsilon[R(\varepsilon)\mid T,S]=0$
for symmetric Gaussian noise. Reliability-Guided Residual Modulation (RGRM) then incorporates the aligned SI features and reliability into the residual representation. The stochastic structure is denoted by $Z_\theta$, and the final reconstruction is
\begin{equation}
\hat X
=
\mu_\theta
+
q(\rho_0,\tau)\odot\sigma_c\odot Z_\theta .
\label{eq:final_reconstruction}
\end{equation}

Thus, $\sigma_c$ specifies the estimated remaining scale, while $q(\rho_0,\tau)$ controls the residual restoration at inference. The detailed noise modulation and RGRM operations are given in the Appendix.

\subsection{Optimization}

Training follows the decomposition above in three stages:
\begin{align}
\mathcal L_{\rm target}
&=
\lambda_R R+\mathcal L_{\rm D}(X,X_b),
\label{eq:target_only_loss}\\
\mathcal L_{\rm det}
&=
\lambda_D\mathcal L_{\rm D}(X,\mu_\theta)
+\lambda_\rho\mathcal L_\rho
+\lambda_N\mathcal L_{\rm NLL},
\label{eq:deterministic_loss}\\
\mathcal L_{\rm stoch}
&=
\lambda_D^s\mathcal L_{\rm D}(X,\hat X)
+\lambda_P^s\mathcal L_{\rm P}(X,\hat X).
\label{eq:stochastic_loss}
\end{align}

We first optimize the target codec to obtain $X_b$. The target codec is then fixed while SI-assisted deterministic reconstruction, reliability prediction,
and residual-scale estimation are optimized. Finally, the deterministic model is fixed and only the stochastic reconstruction is trained, with
$\tau\sim\mathcal U(0,\tau_{\rm train})$. We use MSE for
$\mathcal L_{\rm D}$ and pretrained VGG-LPIPS \citep{lpips} for $\mathcal L_{\rm P}$.

\begin{figure}[t]
    \centering
    \includegraphics[width=0.99\textwidth]{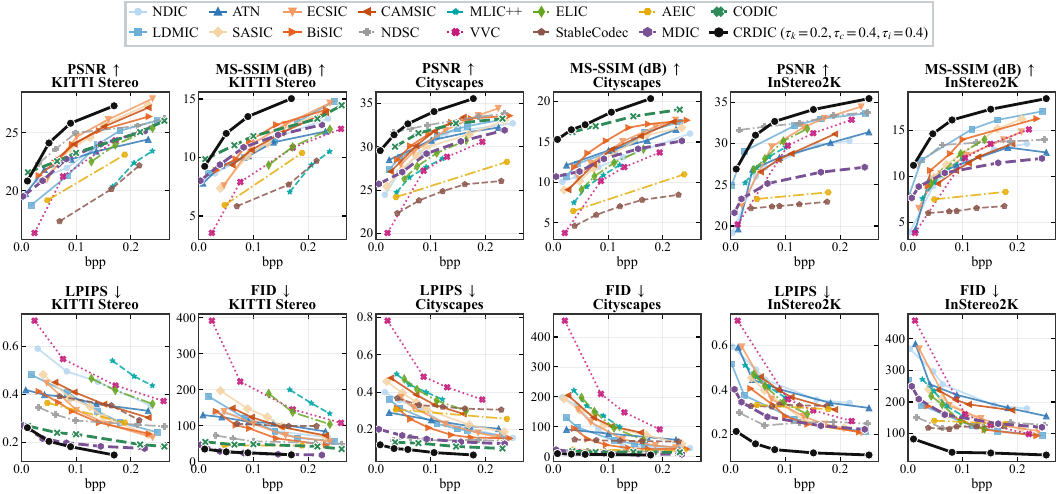}
    \caption{
    Rate-distortion-perception performance on KITTI Stereo, Cityscapes, and InStereo2K. Symbol conventions: $\uparrow$ = higher is better, $\downarrow$ = lower is better.
    }
    \label{fig:main_performance}
\end{figure}



\section{Experiments}\label{result_new}
\subsection{Experimental Settings}
\textbf{Training Setup and Datasets.} We train and evaluate CRDIC on KITTI Stereo~\citep{kitti2012,kitti2015}, Cityscapes~\citep{b36}, and InStereo2K~\citep{instereo2k}. The train/validation/test splits are 1576/790/790 for KITTI Stereo, 2975/500/1525 for Cityscapes, and 2010/50/50 for InStereo2K, where the InStereo2K validation set is randomly sampled from its original training split. KITTI images are center-cropped to $370\times740$ and resized to $128\times256$, Cityscapes images are resized to $128\times256$, and InStereo2K images are resized to $256\times256$.

CRDIC runs use NVIDIA L40 GPUs and Adam with a training
batch size of $8$. The learning rates
for Stages 1--3 are $10^{-4}$, $2\times10^{-5}$, and $2\times10^{-5}$, respectively. The entropy bottleneck uses an auxiliary learning rate of $10^{-3}$ in Stage 1. We use $L=5$ feature levels and stochastic injection at $l_s=3$. Stage 1 starts from random initialization at each target bitrate. Stage 2 uses $\lambda_\rho=0.01$ and $\lambda_N=5\times10^{-4}$ with MSE weight $1$. Stage 3 uses $\lambda_D^s=1$, $\lambda_P^s=0.1$, and
$\tau\sim\mathcal U(0,1)$. 

\textbf{Evaluation Metrics.}
We report bits per pixel (BPP) for compression rate, and use PSNR~\citep{psnr} and MS-SSIM~\citep{msssim} to evaluate reconstruction fidelity. For perceptual quality, LPIPS~\citep{lpips} measures full-reference perceptual similarity, while FID~\citep{fid} evaluates the distributional discrepancy between reconstructed and real images. Additional results on DISTS \citep{dists}, KID~\citep{kid}, and NIQE~\citep{niqe} are provided in the Appendix.

\textbf{Benchmarks.} We compare CRDIC with representative compression methods under correlated-image settings. The decoder-only DIC baselines include
NDIC~\citep{ndic}, ATN~\citep{atn}, and NDSC~\citep{ndsc}. We further include LDMIC~\citep{ldmic}, SASIC~\citep{sasic}, ECSIC~\citep{ecsic},
BiSIC~\citep{bisic}, and CAMSIC~\citep{camsic} as representative multi-view image compression methods. For perception-oriented DIC, we compare with MDIC~\citep{mdic} and CODIC~\citep{codic}. To provide a broader comparison, we also evaluate single-image compression methods, including the traditional VVC codec~\citep{vvc}, learned image codecs ELIC~\citep{elic} and MLIC++~\citep{mlic++}, and perception-oriented generative codecs StableCodec~\citep{stablecodec} and AEIC~\citep{aeic}.

\begin{figure}[t]
    \centering
    \setlength{\tabcolsep}{0.7pt}
    \renewcommand{\arraystretch}{0.94}

    \def\kitticase{figure_new/qualitative/kitti_matched_0042}
    \def\citycase{figure_new/qualitative/city_matched_1516}
    \def\instereocase{figure_new/qualitative/instereo_matched_0022}

    \begin{tabular}{@{}*{6}{C{0.162\textwidth}}@{}}

    {\footnotesize\bfseries Ground truth} &
    {\footnotesize\bfseries ATN} &
    {\footnotesize\bfseries BiSIC} &
    {\footnotesize\bfseries MDIC} &
    {\footnotesize\bfseries CODIC} &
    {\footnotesize\bfseries CRDIC (Ours)} \\



    \qualcell{\citycase}{gt} &
    \qualcell{\citycase}{atn} &
    \qualcell{\citycase}{bisic} &
    \qualcell{\citycase}{mdic} &
    \qualcell{\citycase}{codic} &
    \qualcell{\citycase}{udic} \\

    \rowcolor{orange!8}
    \scriptsize BPP/PSNR$\uparrow$/LPIPS$\downarrow$ &
    \scriptsize 0.0988/30.09/0.3082 &
    \scriptsize 0.0630/30.42/0.2695 &
    \scriptsize 0.0478/26.96/0.1673 &
    \scriptsize 0.0775/31.71/0.1596 &
    \cellcolor{blue!10}\scriptsize\bfseries
    0.0445/32.31/0.0898 \\[2.5pt]

    \qualcell{\instereocase}{gt} &
    \qualcell{\instereocase}{atn} &
    \qualcell{\instereocase}{bisic} &
    \qualcell{\instereocase}{mdic} &
    \qualcell{\instereocase}{codic} &
    \qualcell{\instereocase}{udic} \\

    \rowcolor{orange!8}
    \scriptsize BPP/PSNR$\uparrow$/LPIPS$\downarrow$ &
    \scriptsize 0.0465/27.05/0.4343 &
    \scriptsize 0.0424/25.68/0.4389 &
    \scriptsize 0.0709/28.82/0.1971 &
    \scriptsize 0.0619/26.37/0.3193 &
    \cellcolor{blue!10}\scriptsize\bfseries
    0.0146/29.25/0.1320

    \end{tabular}

    \caption{
    Qualitative comparison on Cityscapes and InStereo2K. 
    }
    \label{fig:main_visual}
\end{figure}

\begin{figure}[t] 
    \centering
    \includegraphics[width=\textwidth]{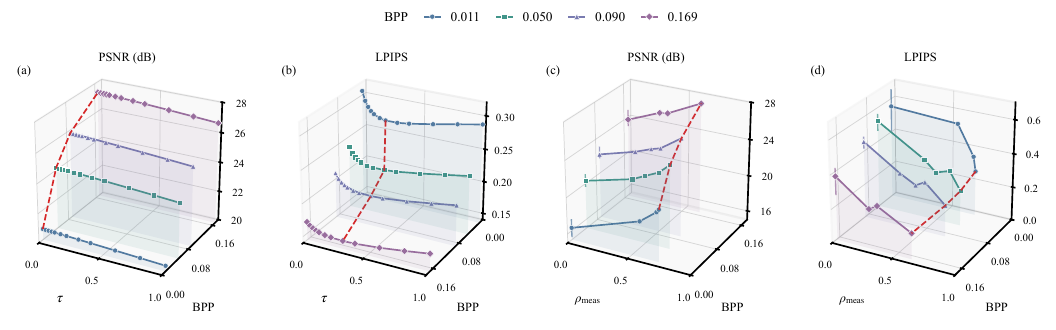}
    \caption{Controlled stochastic reconstruction on KITTI Stereo.
    (a) PSNR and (b) LPIPS under different restoration levels $\tau$ with the original SI. (c) PSNR and (d) LPIPS under different decoder-side SI conditions at $\tau=0.2$. Results are shown across four fixed bitrates.}
    \label{fig:theory_stochastic}
\end{figure}

\subsection{Main Results}

\textbf{Quantitative Comparison.}
We select $\tau$ according to the lowest average LPIPS on the validation set, yielding $\tau_k=0.2$, $\tau_c=0.4$, and $\tau_i=0.4$ for three datasets. As illustrated in Fig.~\ref{fig:main_performance}, CRDIC achieves the best PSNR and MS-SSIM performance across the three datasets, showing that SI-assisted deterministic reconstruction effectively reduces the residual left by the transmitted representation. The remaining uncertainty reflects not only pixel-level reconstruction error, but also potential perceptual gain. By modeling this residual stochastically, CRDIC further achieves consistently lower LPIPS and FID while preserving the content supported by the target representation and SI, indicating favorable distributional quality compared with the diffusion-based methods~\citep{codic,mdic}. Together, these results show that the proposed residual decomposition supports both accurate deterministic reconstruction and perceptually improved stochastic restoration.

\textbf{Visual Comparison.}
Fig.~\ref{fig:main_visual} compares representative reconstructions. Distortion-oriented methods \citep{atn,bisic} tend to lose fine structures and produce smoother local details, while generative reconstruction can recover richer textures but may deviate from the paired target \citep{codic,mdic}. CRDIC better preserves object boundaries and structural detail while maintaining consistency with the target, which is supported by its higher PSNR and lower LPIPS.

\textbf{Controlled Residual Restoration.}
At a fixed bitrate and SI condition, changing $\tau$ only adjusts the
stochastic residual restoration in Eq. (\ref{eq:final_reconstruction}). Figs.~\ref{fig:theory_stochastic}(a) and \ref{fig:theory_stochastic}(b) show that $\tau=0$ gives the highest PSNR at all four bitrates. Increasing $\tau$ to $0.2$ reduces LPIPS by $0.0146$--$0.0382$, with a PSNR decrease of only $0.065$--$0.077$ dB. Further increasing $\tau$ continues to reduce PSNR but does not yield additional LPIPS improvement.

This behavior follows the different quantities represented by the two
metrics. PSNR directly penalizes deviation from the paired target, whereas LPIPS measures perceptual similarity in a learned feature space ~\citep{lpips}. A moderate stochastic residual can restore local variations that are weakly represented by the deterministic estimate and thereby reduce the perceptual feature distance at a small pixel-fidelity cost. As the residual amplitude increases further, the sampled details deviate more from the paired target and LPIPS increases again. Therefore, the variance controlled by $\tau$ does not imply a monotonic change in LPIPS.

Figs.~\ref{fig:theory_stochastic}(c) and
\ref{fig:theory_stochastic}(d) fix $\tau=0.2$ and evaluate CRDIC under
different SI conditions. Changing SI affects both the deterministic correction and the residual passed to the stochastic stage, leading to different PSNR and LPIPS responses. Here, $\rho_{\rm meas}$ summarizes the residual reduction achieved by deterministic reconstruction rather than serving as an independent control variable. The resulting trajectories therefore reflect the joint effect of SI quality, correspondence, and residual structure. Similar $\rho_{\rm meas}$ values can still yield different perceptual quality, showing that this scalar does not fully capture the spatial information provided by SI.

Taken together, the learned reconstruction approximately preserves the
residual variance partition derived from conditional expectation. The
predicted reliability and residual scale track the reduction and magnitude of the remaining residual, while $\tau$ provides controlled restoration of this unresolved component. The observed calibration gaps indicate the approximation between learned decoder statistics and their theoretical conditional quantities, without changing the deterministic and stochastic roles defined by the decomposition.

\subsection{Ablation Study}

Table~\ref{tab:core_ablation} evaluates the main components introduced across
the three training stages. Stage~1 provides the target-only baseline. In
Stage~2, directly incorporating SI already improves both distortion and
perceptual quality, while RACS further reduces BD-LPIPS and BD-DISTS by
$0.0570$ and $0.0295$, and improves BD-PSNR and BD-MS-SSIM by $1.5176$ dB
and $1.7387$ dB, respectively. This confirms that correspondence-aware
alignment and reliability-guided fusion are important for recovering the
SI-predictable residual component $M$.

Stage~3 mainly improves perceptual similarity while causing only minor
changes in distortion. Compared with the Stage~2 model, the
stochastic branch further improves LPIPS and DISTS, indicating that modeling the remaining residual can recover perceptually relevant variation that is not captured by the conditional mean. Removing RGRM reduces these perceptual gains, supporting its role in shaping the stochastic reconstruction according to the remaining SI-conditioned residual.

The odd projection further preserves the intended deterministic--stochastic
separation. Without it, distortion improves but perceptual quality degrades, suggesting that the stochastic branch can deviate from its intended role of modeling variation around $\mu_\theta$. Constraining this residual to remain centered is therefore consistent with the proposed decomposition, where SI-predictable content is recovered deterministically and the remaining uncertainty is modeled stochastically.

\begin{table}[t]
\centering
\caption{
Stage-wise ablation on KITTI Stereo. All BD-Metric values are computed
relative to the Stage-1 target-only model over the common log-BPP interval.
}
\label{tab:core_ablation}

\small
\setlength{\tabcolsep}{3.2pt}
\renewcommand{\arraystretch}{1.08}

\begin{adjustbox}{max width=\columnwidth}
\begin{tabular}{@{}llcccc@{}}
\toprule
Stage & Variant
& BD-LPIPS $\downarrow$
& BD-DISTS $\downarrow$
& BD-PSNR $\uparrow$
& BD-MS-SSIM (dB) $\uparrow$ \\
\midrule

Stage 1
& Target-only
& 0.0000
& 0.0000
& 0.0000
& 0.0000 \\

\midrule

\multirow[c]{2}{*}{Stage 2}
& w/o RACS
& $-0.1915$
& $-0.1154$
& $1.3177$
& $1.9674$ \\
& w RACS
& $-0.2485$
& $-0.1449$
& $2.8353$
& $3.7061$ \\

\midrule

\multirow[c]{3}{*}{Stage 3}
& w/o RGRM
& $-0.2736$
& $-0.1574$
& $2.8294$
& $3.6975$ \\
& w/o odd projection & $-0.2277$ & $-0.1444$ & $3.0361$ & $4.0247$ \\ 
& \textbf{CRDIC (Ours)}
& $-0.2891$
& $-0.1710$
& $2.8183$
& $3.6807$ \\

\bottomrule
\end{tabular}
\end{adjustbox}

\end{table}

\section{Conclusion}\label{conclusion}

This work studies distributed image compression (DIC) through the residual uncertainty remaining after the transmitted representation and decoder-only side information are jointly used. We formulate a conditional residual decomposition that separates the target-only residual into an SI-supported component and an orthogonal remainder, linking SI reliability to deterministic reconstruction error and remaining uncertainty. Based on this formulation, we propose Conditional Residual Decomposition for DIC (CRDIC), which assigns the SI-supported component to deterministic reconstruction and the remaining uncertainty to stochastic modeling. Experiments verify the learned reliability and residual scale while showing improved fidelity and perceptual quality. Overall, CRDIC makes the roles of SI and stochastic reconstruction explicit: SI removes the predictable part of the target-only residual, while stochastic modeling is applied to the uncertainty that remains after joint decoding.

\subsection*{AI Use Statement}
Generative AI tools were used to assist with language editing, figure layout, code and \LaTeX{} debugging, and feedback on manuscript organization and the presentation and interpretation of experimental results. All mathematical derivations, methodological claims, implementations, figures, and reported experimental results were reviewed and verified by the authors. The authors take full responsibility for the content of this submission.

\subsection*{Ethics Statement}
This work studies image compression using established public research datasets. It does not involve human-subject experiments or the collection of new personally identifiable data.

\subsection*{Reproducibility Statement}
Implementation details and experimental settings are provided
in Sections~\ref{method} and~\ref{result_new}, with additional
details in the Appendix. The source code, training instructions,
and pretrained models for selected operating points are
publicly available at \url{https://github.com/Mommqq/CRDIC}.

\subsubsection*{Acknowledgments}
This work was partially supported by the Hubei Province Major Science and Technology Innovation Program (2024BAA011), the Key Research and Development Program of Hubei Province (2025BEB012).

\bibliographystyle{iclr2027_conference}
\bibliography{IEEEabrv,sample_CR}

\appendix
\section{Appendix}

\subsection{Additional Implementation Details of CRDIC}
\label{app:method}

This section provides the implementation details omitted from the main paper,
including target coding, SI correspondence, multi-scale fusion, residual-scale
calibration, and stochastic residual propagation.

\subsubsection{Target Representation and Base Reconstruction}
\label{app:target_codec}

The target encoder and entropy model follow a mean-scale hyperprior.
The analysis transform produces a quantized latent $\hat y_x$, while the
hyper-latent $\hat z_x$ predicts the mean and scale used for entropy coding.
The expected bitrate is
\begin{equation}
R=
\frac{1}{HW}
\mathbb E
\left[
-\log_2 p(\hat y_x\mid\hat z_x)
-\log_2 p(\hat z_x)
\right].
\label{eq:app_rate}
\end{equation}

The target decoder produces the base reconstruction $X_b$ together with
multi-scale target features $\{F_l^x\}_{l=0}^{L-1}$. As described in the main
paper, $X_b$ corresponds to the target-only estimate $m_T$, while the feature
pyramid is used for subsequent SI correspondence and reconstruction.

\subsubsection{Reliability-Aware Correspondence Strategy}
\label{app:racs}

Let $\{F_l^y(Y)\}_{l=0}^{L-1}$ denote the multi-scale features extracted
from the decoder-side image $Y$. To remove the feature response independent
of the available SI, we define
\begin{equation}
\Delta F_l^y
=
F_l^y(Y)-F_l^y(0),
\qquad l=0,\ldots,L-1.
\label{eq:app_si_feature}
\end{equation}
Hence, $\Delta F_l^y=0$ when SI is unavailable.

At each scale, the target and SI features are projected as
\begin{equation}
Q_l=W_l^QF_l^x,\qquad
K_l=W_l^K\Delta F_l^y,\qquad
V_l=W_l^V\Delta F_l^y.
\label{eq:app_qkv}
\end{equation}

After channel-wise normalization, correspondence is searched along the
horizontal disparity range $\mathcal D_l$. For target position $p$ and
disparity $d$, the normalized matching distribution is
\begin{equation}
\pi_l(d,p)
=
\frac{
\exp\!\left(
\gamma
\langle
\bar Q_l(p),\bar K_l(p-d)
\rangle
\right)}
{
\sum_{d'\in\mathcal D_l}
\exp\!\left(
\gamma
\langle
\bar Q_l(p),\bar K_l(p-d')
\rangle
\right)
},
\label{eq:app_disparity}
\end{equation}
where $\gamma$ is the cost-volume temperature. The aligned SI feature is
\begin{equation}
\Delta\bar F_l^y(p)
=
\sum_{d\in\mathcal D_l}
\pi_l(d,p)V_l(p-d).
\label{eq:app_alignment}
\end{equation}

The disparity distribution also provides local correspondence cues. We use
its normalized concentration, peak probability, and peak margin:
\begin{equation}
\begin{aligned}
c_l(p)
&=
1-
\frac{H(\pi_l(\cdot,p))}
{\log|\mathcal D_l|},\\
s_l^{(1)}(p)
&=
\max_{d\in\mathcal D_l}\pi_l(d,p),\\
m_l(p)
&=
s_l^{(1)}(p)-s_l^{(2)}(p),
\end{aligned}
\label{eq:app_correspondence_cues}
\end{equation}
where
$H(\pi_l)=-\sum_{d\in\mathcal D_l}\pi_l(d,p)\log\pi_l(d,p)$
and $s_l^{(2)}(p)$ is the second-largest correspondence probability.

These quantities are combined with the target query and aligned SI feature:
\begin{equation}
A_l
=
\operatorname{Concat}
\left[
Q_l,
\Delta\bar F_l^y,
|Q_l-\Delta\bar F_l^y|,
c_l,
s_l^{(1)},
m_l
\right].
\label{eq:app_correspondence_feature}
\end{equation}

An SI availability indicator $a_l\in\{0,1\}$ ensures zero SI contribution
when the side image is unavailable. The fusion gate and reliability map are
predicted as
\begin{equation}
g_l=a_lh_l^g(A_l),
\qquad
\rho_l=a_lh_l^\rho(A_l).
\label{eq:app_gate_reliability}
\end{equation}
The gate $g_l$ controls SI contribution to deterministic reconstruction,
while $\rho_l$ estimates the corresponding local residual reduction.

\subsubsection{Multi-scale SI Fusion}
\label{app:fusion}

The aligned SI feature is incorporated into the target decoder through a
gated correction. At each scale,
\begin{equation}
\Delta_l
=
\phi_l(F_l^x,\Delta\bar F_l^y)
-
\phi_l(F_l^x,0),
\label{eq:app_fusion_correction}
\end{equation}
and
\begin{equation}
\tilde F_l^x
=
F_l^x
+
\alpha_l g_l\odot\tanh(\Delta_l),
\label{eq:app_gated_fusion}
\end{equation}
where $\phi_l$ denotes the fusion mapping and $\alpha_l$ controls the
correction magnitude. The subtraction removes the response of the fusion
mapping without SI, so that $\Delta_l$ contains only the SI-dependent
correction.

At the finest scale, the fused representation is mapped to
\begin{equation}
\Delta_\mu
=
s_{\max}
\tanh\!\left(h_\mu(\tilde F_0^x)\right),
\label{eq:app_image_correction}
\end{equation}
which is used in the deterministic reconstruction defined in
Eq.~(\ref{eq:conditional_mean}) of the main paper.

\subsubsection{Reliability Supervision}
\label{app:reliability}

The reliability target in Eq.~(\ref{eq:rho_supervision}) is constructed from
the reduction in local reconstruction error. We first compute
\begin{equation}
\begin{aligned}
e^b(p)
&=
\frac{1}{3}
\|X(p)-X_b(p)\|_2^2,\\
e^c(p)
&=
\frac{1}{3}
\|X(p)-\mu_\theta(p)\|_2^2,
\end{aligned}
\label{eq:app_error_maps}
\end{equation}
and obtain the locally averaged errors
\begin{equation}
D^b=\mathcal A(e^b),
\qquad
D^c=\mathcal A(e^c),
\label{eq:app_local_error}
\end{equation}
where $\mathcal A(\cdot)$ denotes local average filtering.

The full-resolution reliability target is then obtained from their relative
reduction as defined in the main paper. For feature level $l$, it is resized
and detached from the reconstruction graph:
\begin{equation}
\rho_l^*
=
\operatorname{sg}
\left[
\mathcal R_l(\rho^*)
\right].
\label{eq:app_reliability_resize}
\end{equation}
The resulting targets supervise the multi-scale reliability predictions
through $\mathcal L_\rho$ in Eq.~(\ref{eq:rho_supervision}).

\subsection{Residual-scale Calibration}
\label{app:residual_scale}

The reference scale $\sigma_0=h_\sigma(X_b)$ is predicted solely from the
target-only reconstruction. The conditional residual scale $\sigma_c$ is
then obtained from Eq.~(\ref{eq:conditional_scale}) in the main paper.

Let
\begin{equation}
r_c=X-\mu_\theta
\end{equation}
denote the residual remaining after deterministic reconstruction. Under the Gaussian scale objective, the optimal prediction satisfies
\begin{equation}
\sigma_c^2(T,S)
=
\mathbb E\!\left[
(X-\mu_\theta)^2\mid T,S
\right].
\end{equation}

When $\mu_\theta$ approaches $\mathbb E[X\mid T,S]$, this quantity estimates $\operatorname{Var}(X\mid T,S)$. Averaging it over $S$ conditioned on $T$ recovers the theoretical remaining variance $V_{T,S}$ in
Eq.~(\ref{eq:variance_decomposition}).

\subsubsection{Stochastic Residual Propagation and RGRM}
\label{app:rgrm}

At decoder level $l_s$, we draw
$\varepsilon\sim\mathcal N(0,I)$ and modulate it using the deterministic
conditioning features
\begin{equation}
\mathcal C_{l_s}
=
\left\{
\tilde F_{l_s}^x,
\Delta\bar F_{l_s}^y,
\rho_{l_s}
\right\}.
\end{equation}
The modulation scale and stochastic input are
\begin{equation}
a_{l_s}
=
g_\varepsilon(\mathcal C_{l_s}),
\qquad
n_\varepsilon
=
a_{l_s}\odot\varepsilon .
\label{eq:app_noise_modulation}
\end{equation}

The antithetic projection in Eq.~(\ref{eq:antithetic}) ensures
\begin{equation}
R_{l_s}(-\varepsilon)
=
-R_{l_s}(\varepsilon),
\end{equation}
and therefore
\begin{equation}
\mathbb E_\varepsilon
\left[
R_{l_s}(\varepsilon)\mid T,S
\right]
=0
\end{equation}
for symmetric Gaussian noise.

The stochastic feature is then propagated to finer decoder scales. Let
$r_l$ denote the upsampled residual from the preceding scale. RGRM predicts
\begin{equation}
\gamma_l
=
c_l(\Delta\bar F_l^y,\rho_l)
\end{equation}
and updates the residual as
\begin{equation}
R_l
=
r_l\odot
\left[
1+
\eta\rho_l\odot\tanh(\gamma_l)
\right],
\label{eq:app_residual_update}
\end{equation}
where $\eta$ controls the modulation strength. When $\rho_l=0$, the update
reduces to $R_l=r_l$.

At the finest level, $R_0$ is projected to an image-domain residual
$R_{\rm raw}$. Its low-frequency component and sample-wise mean are removed,
after which the residual is normalized to obtain $Z_\theta$. This removes
sample-dependent global scale while retaining the learned spatial and
cross-channel structure. The final amplitude is subsequently determined by
$q(\rho_0,\tau)\sigma_c$ as defined in
Eq.~(\ref{eq:final_reconstruction}).

\subsubsection{Detailed Process of Optimization}

We first optimize the target codec to obtain the target-only reconstruction, then introduce SI to learn the deterministic residual reduction and the
remaining residual scale, and finally optimize stochastic residual reconstruction with the deterministic model fixed. We use MSE $\mathcal L_{\rm D}$ for reconstruction fidelity and pretrained LPIPS $\mathcal L_{\rm P}$ for perceptual quality in the stochastic stage. The reliability loss $\mathcal L_\rho$ and residual-scale loss
$\mathcal L_{\rm NLL}$ are defined in Eq.~(\ref{eq:rho_supervision_loss}) and Eq. (\ref{eq:conditional_nll}), respectively.

\textbf{Target-only Codec Optimization.}
We first train the target codec from random initialization without using SI:
\begin{equation}
\mathcal L_{\rm target}
=
\lambda_R R
+
\mathcal L_{\rm D}(X,X_b),
\label{eq:target_only_loss_appendix}
\end{equation}
where the rate weight $\lambda_R$ is set separately for each operating point. This stage determines the transmitted target representation and the base reconstruction $X_b$, corresponding to the target-only estimate $m_T$ in the theoretical formulation.

\textbf{SI-assisted Deterministic Optimization.}
We then fix the target codec and train the SI-assisted deterministic model to refine $X_b$ while estimating the associated reliability and remaining residual scale.
The objective is
\begin{equation}
\mathcal L_{\rm det}
=
\lambda_D \mathcal L_{\rm D}(X,\mu_\theta)
+
\lambda_\rho\mathcal L_\rho
+
\lambda_N\mathcal L_{\rm NLL}.
\label{eq:deterministic_loss_appendix}
\end{equation}

The SI-dependent correction is initialized to zero, such that $\mu_\theta=X_b$ at the beginning of this stage. Since the target codec is fixed, the bitrate $R$ and base reconstruction $X_b$ remain unchanged while
the SI-dependent modules learn the residual component supported by $Y$. The loss $\mathcal L_\rho$ constrains the predicted reliability, while $\mathcal L_{\rm NLL}$ calibrates $\sigma_c$ to the residual remaining around
$\mu_\theta$. 

\textbf{Stochastic Residual Optimization.}
Finally, we freeze the target codec and all SI-assisted deterministic modules,
so that $\mu_\theta$, $\rho_l$, and $\sigma_c$ remain fixed, and optimize only
the stochastic residual modules. During training,
$\tau\sim\mathcal U(0,\tau_{\rm train})$, and the objective is
\begin{equation}
\mathcal L_{\rm stoch}
=
\lambda_D^s\mathcal L_{\rm D}(X,\hat X)
+
\lambda_P^s\mathcal L_{\rm P}(X,\hat X).
\label{eq:stochastic_loss_appendix}
\end{equation}

For each sampled $\tau$, the factor
$q(\rho_0,\tau)\sigma_c$ determines the residual amplitude, while the
stochastic modules learn the residual structure represented by $Z_\theta$.

\begin{figure}[t]
    \centering
    \includegraphics[width=\textwidth]{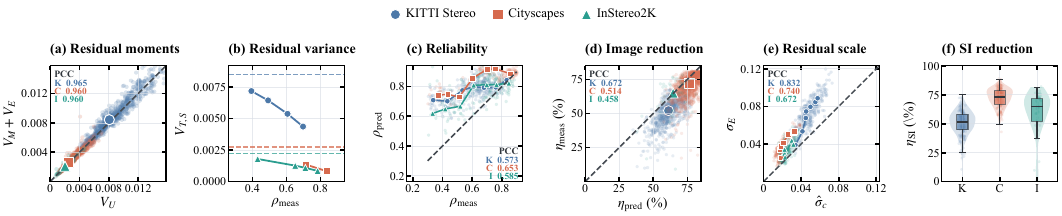}
    \caption{
    Validation of the conditional residual decomposition on KITTI Stereo,
    Cityscapes, and InStereo2K.
    (a) Residual second-moment relation.
    (b) Remaining residual variance under different SI reliability levels.
    (c) Predicted versus measured reliability.
    (d) Predicted versus measured residual reduction.
    (e) Predicted residual scale versus measured residual RMS.
    (f) Distribution of the image-level SI residual reduction $\eta_{\rm SI}$. Dashed diagonals denote identity, and dashed horizontal lines in (b)
    indicate the target-only residual variance.
    }
    \label{fig:theory_reliability}
\end{figure}

\subsection{Theory Discussion}
We examine whether the learned CRDIC model follows the residual relations derived in Sec.~\ref{method}. For controlled comparisons, the transmitted target representation and $X_b$ are fixed, and only decoder-side SI or the stochastic restoration level is varied.

\textbf{Conditional Residual Decomposition.}
For the learned decoder, we define
\begin{equation}
U=X-X_b,\qquad
M=\mu_\theta-X_b,\qquad
E=X-\mu_\theta .
\end{equation}

The conditional residual decomposition gives
$\mathbb E[ME\mid T]=0$ and hence $V_U=V_M+V_E$ for the ideal conditional estimates. To examine this relation in the learned model, we measure
\begin{equation}
\kappa_{ME}
=
\frac{\langle M,E\rangle}
{\sqrt{V_MV_E}},
\label{eq:empirical_cross_moment}
\end{equation}
where $V_M=\langle M,M\rangle$ and $V_E=\langle E,E\rangle$.

Fig.~\ref{fig:theory_reliability}(a) compares $V_U$ with $V_M+V_E$ for individual images. The pooled $\kappa_{ME}$ values are $-0.038$, $0.0002$, and $-0.015$ on KITTI Stereo, Cityscapes, and InStereo2K, respectively.
The corresponding correlations are $0.965$, $0.960$, and $0.960$, with median relative differences below $5.5\%$. The small cross moments and the concentration around the identity line show that the learned residual components approximately retain the orthogonality underlying the theoretical variance decomposition.

For each image, we further measure the fraction of the target-only residual removed after SI-assisted reconstruction as
\begin{equation}
\eta_{{\rm SI},i}
=
1-\frac{V_{E,i}}{V_{U,i}}.
\label{eq:empirical_si_recovery}
\end{equation}

Fig.~\ref{fig:theory_reliability}(f) summarizes $\eta_{\rm SI}$ over the complete test sets. SI removes a substantial fraction of the target-only residual across all three datasets, while the within-dataset spread and the differences across datasets show that its contribution varies considerably with the target--SI pair. This variation supports estimating reliability from the available target and SI features
instead of assuming a fixed contribution from SI.

\begin{figure}[t]
    \centering
    \includegraphics[width=\textwidth]{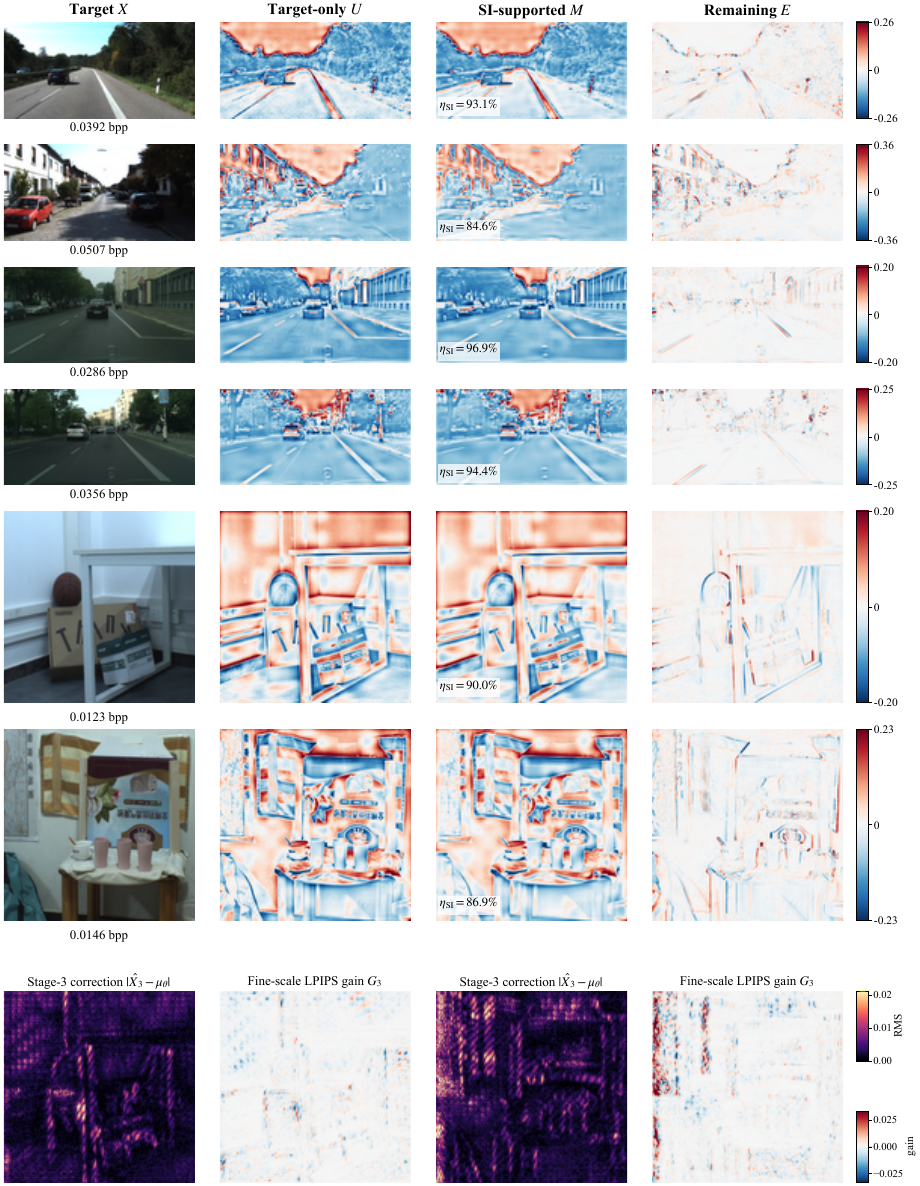}
    \caption{Additional conditional-residual decompositions and Stage-3 corrections. The first six rows show $X$, the target-only residual $U=X-X_b$, the SI-supported component $M=\mu_\theta-X_b$, and the remaining residual $E=X-\mu_\theta$ on KITTI Stereo, Cityscapes, and InStereo2K. Each $M$ panel reports $\eta_{\rm SI}=1-V_E/V_U$. The last row shows the Stage-3 correction magnitude $|\hat X_3-\mu_\theta|$ and the corresponding fine-scale LPIPS gain $G_3$ for two InStereo2K examples. }
    \label{fig:appendix_residuals}
\end{figure}

Fig.~\ref{fig:appendix_residuals} further provides spatial examples of the learned decomposition. The SI-supported component $M$ preserves most of the structured content in the target-only residual $U$, while the remaining residual $E$ is substantially reduced and becomes concentrated around object boundaries, occlusions, thin structures, and local appearance details. This behavior indicates that SI does not merely attenuate the residual magnitude, but selectively explains the component that can be inferred from cross-view correspondence, leaving a more localized residual after joint conditioning.

The spatial overlap that remains between $M$ and $E$ does not contradict the orthogonality in Eq.~(\ref{eq:conditional_orthogonality}), since the theoretical constraint concerns their conditional cross moment rather than disjoint spatial support. In practice, the same boundary or texture region may contain both an SI-predictable component and an unresolved component, while their aggregate interaction remains close to orthogonal as verified in Fig.~\ref{fig:theory_reliability}(a).

The last row further relates this remaining residual to Stage~3 stochastic
reconstruction. The Stage~3 correction is concentrated on fine structures
and local details that remain prominent in $E$, and these regions frequently coincide with positive fine-scale LPIPS gain. This suggests that the residual remaining after deterministic reconstruction contains perceptually relevant variation, providing the spatial motivation for modeling $E$ stochastically rather than treating it solely as a pixel-level reconstruction error.

\textbf{SI Reliability and Remaining Residual Scale.}
According to Eq.~(\ref{eq:rho_definition}), reliability measures the fraction of target-only residual variance explained by SI. The theoretical $\rho(T)$ is a conditional population quantity and cannot be observed directly for an individual reconstruction. We therefore use the measured residual reduction under a fixed target bitstream to define
\begin{equation}
\rho_{\rm meas}
=
\sqrt{\left[1-\frac{D_c}{D_b}\right]_+},
\label{eq:operational_reliability}
\end{equation}
where $D_b$ and $D_c$ denote the target-only and SI-assisted residual
energies. The decoder prediction is denoted by $\rho_{\rm pred}$.

Fig.~\ref{fig:theory_reliability}(b) shows that the remaining residual variance decreases with increasing $\rho_{\rm meas}$. The three datasets have different absolute levels because their target-only residual variances differ, while each follows the relation
$V_{T,S}=V_T(1-\rho^2)$ derived in Sec.~\ref{method}. This result connects the measured SI contribution to the reduction in the residual left after joint conditioning.

In Fig.~\ref{fig:theory_reliability}(c), $\rho_{\rm pred}$ increases consistently with $\rho_{\rm meas}$ under
different SI conditions, showing that the decoder can distinguish changes
in the amount of residual reduction provided by SI. The binned predictions
remain above the identity line over part of the range, indicating a tendency
to overestimate reliability when SI becomes less effective. This discrepancy
is expected because $\rho_{\rm pred}$ is inferred from local target and SI
features, while $\rho_{\rm meas}$ is obtained from the realized reduction of
the reconstruction residual. Changes in SI may preserve local feature
correspondence without producing an equivalent reduction in reconstruction
error, and the clipping in Eq.~(\ref{eq:operational_reliability}) further
compresses different low-reliability cases into the same measured range.

Fig.~\ref{fig:theory_reliability}(d) further examines whether the spatial
reliability prediction translates into the expected reduction at the image
level. The predicted and measured reductions maintain a clear positive
relation across the three datasets, while their spread and dataset-dependent
offsets show that local reliability cannot determine the final reduction
exactly. The final reconstruction also depends on how accurately the
SI-supported correction is recovered at each location. These results support
the use of $\rho_l$ as a relative measure of SI contribution for spatial
control.

Fig.~\ref{fig:theory_reliability}(e) compares the predicted residual scale
with the RMS of the residual remaining after deterministic reconstruction.
The predicted scale follows the change in residual magnitude across all three datasets, but is generally lower than the measured value, with a larger gap for samples with larger residuals. This behavior is related to the coupling $\sigma_c=\sigma_0\sqrt{1-\rho_0^2}$: an overestimated reliability directly reduces the predicted remaining scale, so the calibration bias observed in Figs.~\ref{fig:theory_reliability}(c) and
\ref{fig:theory_reliability}(d) is propagated to $\sigma_c$. In addition,
$\sigma_0$ itself is predicted from the target-only reconstruction, which
limits the absolute accuracy of the resulting scale. Despite this bias,
$\sigma_c$ preserves the relative variation of the remaining residual and
therefore provides a meaningful amplitude constraint for stochastic
reconstruction.

\begin{figure}[t]
    \centering
    \includegraphics[width=\textwidth]{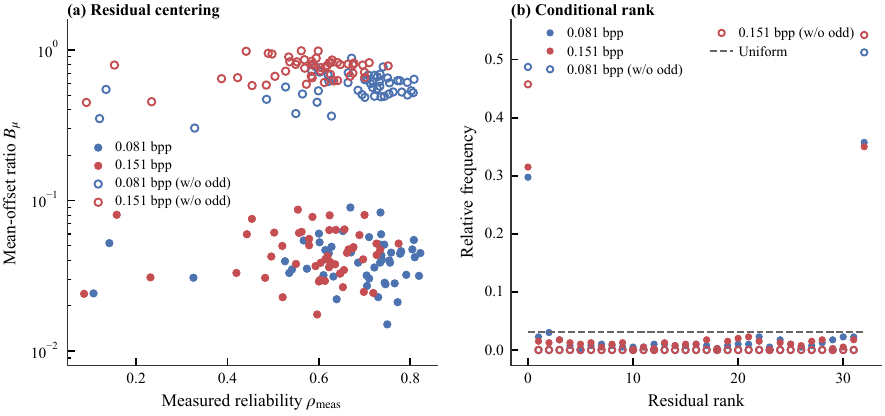}
    \caption{Stochastic residual behavior on InStereo2K at the two trained
    bitrates, comparing the full model with the
    ``w/o odd projection'' ablation (filled vs.\ open markers). (a) Per-image mean-offset ratio $B_\mu$ against the measured reliability $\rho_{\rm meas}$ on a logarithmic axis. (b) Rank distribution of the remaining residual $E$ among $K=32$ stochastic samples, with the dashed line denoting the uniform
    reference.}
    \label{fig:stochastic_limitation}
\end{figure}

\subsection{Effect of Side Information under Degradation}
\label{app:si_degradation}

\begin{figure}[t]
    \centering
    \includegraphics[width=\textwidth]{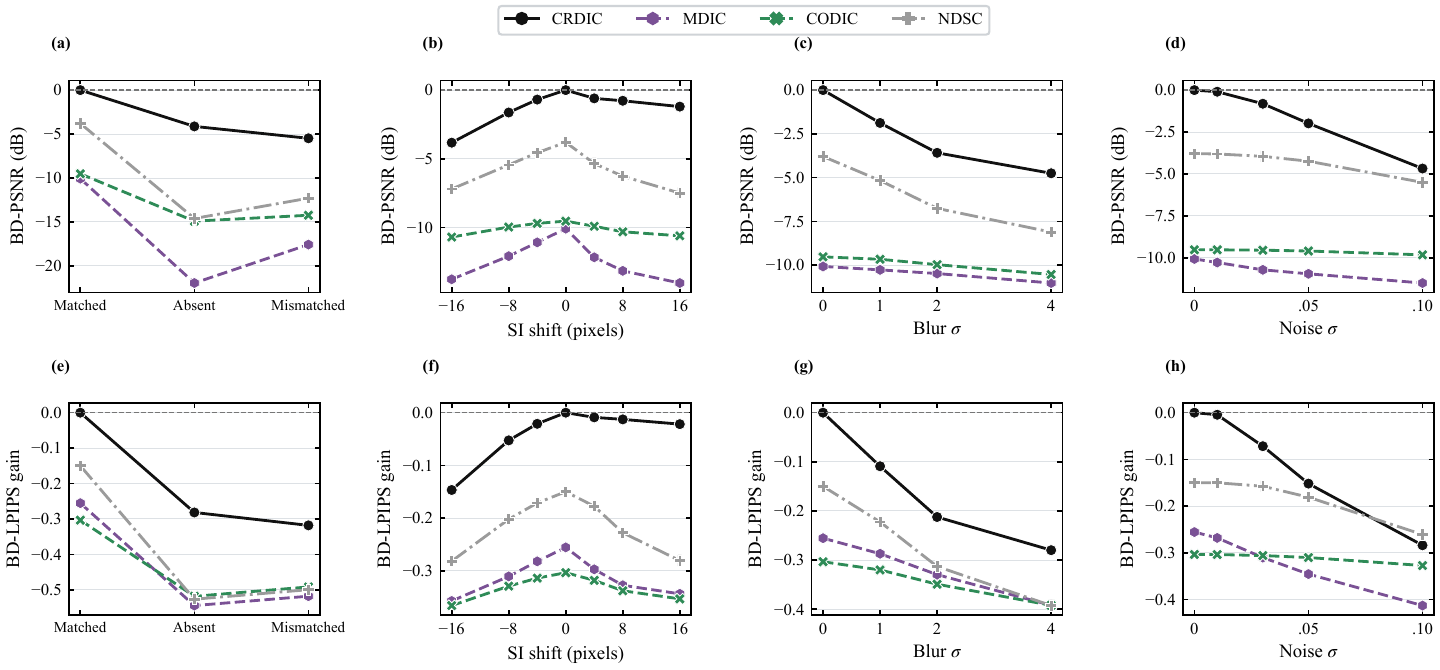}
    \caption{Reconstruction quality under different decoder-side SI conditions on InStereo2K. The first row reports BD-PSNR and the second row reports BD-LPIPS gain relative to CRDIC with matched SI at $\tau=0$. A higher value indicates better reconstruction quality. The comparisons use the bitrate interval from 0.0159 to
    0.1624 bpp and integrate the quality difference over log bitrate using piecewise cubic interpolation. Panels (a) and (e) show matched, absent, and mismatched image SI. Panels (b) and (f) show horizontal shifts. Panels (c) and (g) show Gaussian blur. Panels (d) and (h) show additive Gaussian noise. Mismatched SI is taken from another test pair.}
    \label{fig:si_degradation_rebuttal}
\end{figure}

Figure~\ref{fig:si_degradation_rebuttal} compares CRDIC with MDIC,
CODIC, and NDSC under matched and degraded SI on InStereo2K. The reference is the matched-SI CRDIC curve at $\tau=0$. All methods are evaluated over the same bitrate interval, which allows their reconstruction quality to be compared under each SI condition.

Matched SI provides the highest reconstruction quality for CRDIC among the evaluated SI conditions. When the image SI is blurred with $\sigma=2$, CRDIC retains BD-PSNR advantages of 3.17, 6.39, and 6.90 dB over NDSC, CODIC, and MDIC, respectively. Its corresponding BD-LPIPS gains are 0.101, 0.137, and 0.117. These results show that CRDIC continues to exploit useful information from moderately blurred SI and maintains higher reconstruction quality than the evaluated methods in this setting.

The response to horizontal shifts depends on their direction. At a shift of $-16$ pixels, the BD-PSNR of CRDIC decreases by 3.82 dB relative to its matched-SI reference, while the decrease is 1.20 dB at $+16$ pixels. This difference is consistent with the directional structure of stereo correspondence. Under stronger perturbations, the quality of CRDIC also decreases. For example, noise with $\sigma=0.10$ reduces its BD-PSNR by 4.68 dB, and NDSC obtains a lower BD-LPIPS than CRDIC under this noise condition. The results therefore characterize both the reconstruction benefit of SI and its dependence on SI quality.

\subsection{Limitations and Future Directions}

The theoretical formulation uses $E'\sim p(E\mid T,S)$ to characterize the residual variation that remains unresolved after conditioning on both the transmitted representation and SI. In CRDIC, this ideal sample is approximated by a learned stochastic residual centered around the deterministic reconstruction $\mu_\theta$, with its structure and amplitude constrained by the decoder. The current model does
not explicitly reproduce the complete conditional distribution of $E$. To examine the behavior of this approximation, we evaluate the full model and the w/o odd projection variant at two InStereo2K operating points. For each fixed $(T,S)$ and $\mu_\theta$, $K=32$ stochastic reconstructions are sampled at $\tau=1$ and compared with the observed remaining residual $E=X-\mu_\theta$.

Fig.~\ref{fig:stochastic_limitation}(a) shows that the mean-offset ratio $B_\mu$ remains small for the full model across both bitrates and different reliability levels, while removing the odd projection introduces a much larger offset. This agrees with the intended role of the odd construction in keeping stochastic reconstruction centered around $\mu_\theta$ under
symmetric noise. The rank distributions in Fig.~\ref{fig:stochastic_limitation}(b) provide a complementary view. For the full model, the approximately symmetric accumulation at the two boundary ranks is consistent with the small mean offset, but also indicates that the generated residual covers a narrower range of variation than the ideal conditional model. This behavior is consistent with the conservative residual-scale estimation observed earlier in
Fig.~\ref{fig:theory_reliability}(e), and becomes more pronounced when the odd projection is removed. The results therefore suggest that the current approximation preserves the intended residual centering while only partially representing the variation left after deterministic reconstruction.

\begin{table}[t]
\centering
\caption{Remaining-scale estimation and stochastic-restoration diagnostics on InStereo2K. Boundary ranks are evaluated at $\tau=1$ with $K=32$, and quality differences are computed as rescaled minus original.}
\label{tab:scale_restoration_diagnostics}
\small
\setlength{\tabcolsep}{4pt}
\begin{tabular}{c|cc|cc|cc}
\toprule
& \multicolumn{2}{c|}{Scale bias (\%)}
& \multicolumn{2}{c|}{Boundary ranks (\%)}
& \multicolumn{2}{c}{Quality change} \\
\cmidrule(lr){2-3}
\cmidrule(lr){4-5}
\cmidrule(lr){6-7}
BPP
& Predicted
& Local target
& Original
& Rescaled
& $\Delta$PSNR (dB)
& $\Delta$LPIPS \\
\midrule
0.01020 & $-28.52$ & $-2.70$
& 59.75 & 13.25
& $-4.553$ & $+0.2203$ \\

0.08062 & $-10.26$ & $+2.89$
& 65.50 & 11.25
& $-7.081$ & $+0.2547$ \\

0.15134 & $-0.84$ & $+1.42$
& 66.50& 11.00
& $-7.783$ & $+0.2870$ \\

0.25281 & $+6.27$ & $+3.70$
& 62.00 & 6.75
& $-7.631$ & $+0.2810$ \\
\bottomrule
\end{tabular}
\end{table}

To further characterize this discrepancy, we examine the accuracy of the estimated residual scale and the effect of improved statistical coverage on reconstruction quality.

\paragraph{Statistical calibration and reconstruction quality.}
Beyond scale estimation, we examine whether improving the stochastic residual coverage observed in Fig.~\ref{fig:stochastic_limitation}(b) also improves reconstruction quality. The stochastic residual amplitude is rescaled according to conditional-rank statistics, with the trained model fixed.

As shown in Table~\ref{tab:scale_restoration_diagnostics}, the combined boundary-rank frequency decreases from $59.75$--$66.50\%$ to $6.75$--$13.25\%$, approaching the uniform reference of $6.06\%$. Meanwhile, PSNR decreases by $4.553$--$7.783$ dB and LPIPS increases by $0.2203$--$0.2870$. This reveals a distinction between statistical coverage and reconstruction-oriented optimization. Since the stochastic branch is optimized using MSE and LPIPS, its learned distribution reflects the objectives of reconstruction fidelity and perceptual quality. Improved statistical coverage through amplitude rescaling therefore does not necessarily yield better reconstruction quality.

\paragraph{Practical interpretation of $\tau$.}
The preceding analyses also clarify the interpretation of the restoration parameter $\tau$. Its practical role is to control the relative strength of stochastic restoration within the learned residual model. Setting $\tau=0$ yields deterministic reconstruction, while increasing $\tau$ progressively enhances stochastic restoration around $\mu_\theta$. The resulting variation depends on the estimated residual scale and learned stochastic distribution. As demonstrated in Fig.~\ref{fig:theory_stochastic}, varying $\tau$ enables continuous adjustment of the distortion--perception trade-off without modifying the transmitted bitstream or retraining the model.

Overall, the current formulation provides a stable centered residual model and controlled stochastic restoration, with the experiments showing favorable fidelity and perceptual performance. Its main limitation is that the learned stochastic residual captures only part of the conditional variation remaining after deterministic reconstruction. The additional analyses further characterize this gap through the bitrate-dependent scale estimation bias and the differences between statistical coverage and reconstruction quality. Future work may improve this approximation through a more distribution-aware characterization of the remaining residual while preserving the deterministic--stochastic decomposition of CRDIC.

\subsection{Complexity Analysis}

Table~\ref{tab:complexity} compares computational complexity and BD-Metrics on KITTI Stereo. The Bjøntegaard Delta metrics~\citep{bdrate1,bdrate2} summarize the average difference over the common bitrate range. DIC favors lightweight independent encoding and shifts correlation exploitation to the decoder. CRDIC follows this principle, using only $2.75$M encoder parameters and $0.0033$ s of encoding time. Although NDSC is lighter, its distortion and perceptual performance are both weaker.

The additional cost of CRDIC lies mainly in decoder-side SI modeling. With $12.20$M decoder parameters and $0.0246$ s decoding time, CRDIC remains much faster than diffusion-based DIC, decoding about $18.7\times$ faster than MDIC and $23.2\times$ faster than CODIC. Meanwhile, it achieves the highest BD-PSNR and the lowest BD-LPIPS, showing a favorable trade-off between decoding cost and reconstruction quality.

All runtimes in Table~\ref{tab:complexity} are measured with batch size $1$ and $128\times256$ input resolution. Each method is run for $50$ warm-up iterations followed by $200$ timed forward passes. We report the mean and standard deviation over the timed runs. Arithmetic coding is excluded so that the comparison reflects the neural encoder and decoder computation.

\begin{table}[t]
\centering
\caption{
Complexity and BD-Metric comparison on KITTI Stereo.
BD-Metrics are computed relative to LDMIC; $\downarrow$/$\uparrow$
indicate lower/higher is better.
}
\label{tab:complexity}
\setlength{\tabcolsep}{4.6pt}
\renewcommand{\arraystretch}{1.08}

\resizebox{\textwidth}{!}{%
\begin{tabular}{cccccccc}
\toprule
\multirow{2}{*}{Method} &
\multicolumn{2}{c}{Params. (M)} &
\multirow{2}{*}{FLOPs (G)} &
\multicolumn{2}{c}{Time (s)} &
\multicolumn{2}{c}{BD-Metric} \\
\cmidrule(lr){2-3}
\cmidrule(lr){5-6}
\cmidrule(lr){7-8}
& Enc. & Dec. & & Enc. & Dec. &
BD-LPIPS $\downarrow$ & BD-PSNR $\uparrow$ \\
\midrule

NDIC~\citep{ndic}
& 17.40 & 7.63 & 19.88
& $0.0115{\pm}0.0010$
& $0.0042{\pm}0.0001$
& 0.1063 & 0.5940 \\

ATN~\citep{atn}
& 8.70 & 21.01 & 322.53
& $0.0115{\pm}0.0010$
& $0.0246{\pm}0.0014$
& -0.0212 & 1.0896 \\

NDSC~\citep{ndsc}
& \textbf{0.93} & \textbf{1.66} & 16.40
& $\mathbf{0.0016{\pm}0.0001}$
& $\mathbf{0.0032{\pm}0.0002}$
& -0.0778 & 2.1922 \\

LDMIC~\citep{ldmic}
& 7.73 & 5.96 & 21.22
& $0.0062{\pm}0.0004$
& $0.0073{\pm}0.0008$
& 0.0000 & 0.0000 \\

SASIC~\citep{sasic}
& 3.58 & 3.01 & 108.72
& $0.0342{\pm}0.0032$
& $0.0139{\pm}0.0005$
& -0.0058 & 1.6510 \\

ECSIC~\citep{ecsic}
& 15.08 & 10.67 & \textbf{7.26}
& $0.0102{\pm}0.0025$
& $0.0052{\pm}0.0003$
& -0.0330 & 1.9554 \\

BiSIC~\citep{bisic}
& 51.20 & 27.02 & 130.26
& $0.1055{\pm}0.0011$
& $0.0100{\pm}0.0017$
& -0.0495 & 1.6185 \\

CAMSIC~\citep{camsic}
& 48.53 & 7.34 & 235.99
& $0.2039{\pm}0.0071$
& $0.2240{\pm}0.0112$
& 0.0334 & 1.6451 \\

\midrule

MDIC (5 steps)~\citep{mdic}
& 5.87 & 1281.61 & 827.04
& $0.0120{\pm}0.0010$
& $0.4610{\pm}0.0020$
& -0.2032 & 0.9528 \\

CODIC (50 steps)~\citep{codic}
& 11.38 & 59.63 & 2467.35
& $0.0074{\pm}0.0005$
& $0.5700{\pm}0.0048$
& -0.0368 & 0.9888 \\

\textbf{CRDIC}
& 2.75 & 12.20 & 71.14
& $0.0033{\pm}0.0001$
& $0.0246{\pm}0.0004$
& \textbf{-0.2109}
& \textbf{3.9478} \\

\bottomrule
\end{tabular}
}
\end{table}

\begin{figure}[h]
    \centering
    \includegraphics[width=0.9\textwidth]{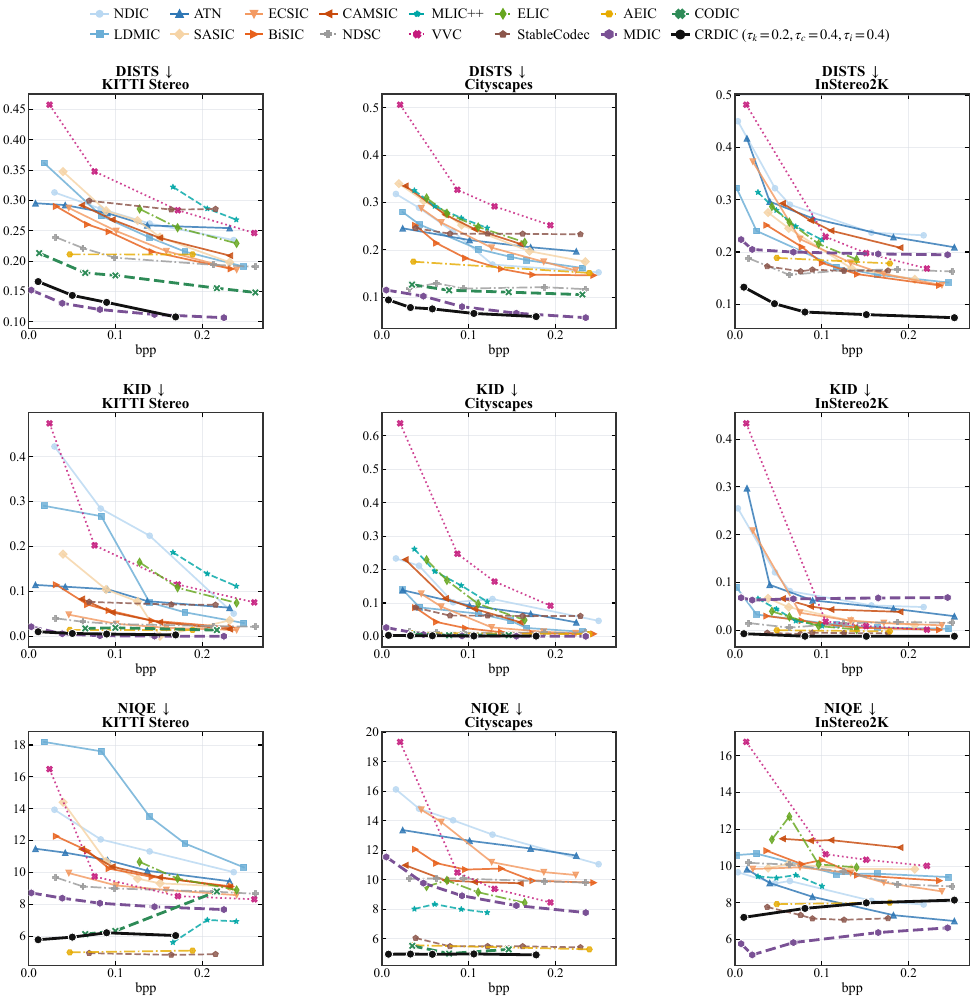}
    \caption{Additional rate--perception results on KITTI Stereo,
    Cityscapes, and InStereo2K. Lower DISTS, KID, and NIQE are better.}
    \label{fig:appendix_perception}
\end{figure}

\subsection{Practical Applications and Future Directions}
\label{app:practical_applications}

\begin{figure}[ht]
    \centering
    \includegraphics[width=0.99\columnwidth]{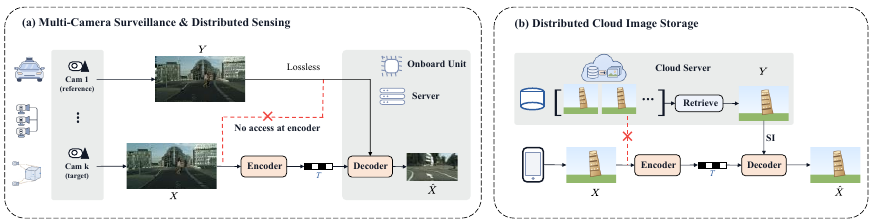}
    \caption{
    Practical applications and future directions of asymmetric DIC.
    (a) Multi-camera surveillance and distributed sensing, where a central server or onboard unit exploits an already available reference view $Y$ to reconstruct independently compressed target images $X$.
    (b) A prospective distributed cloud image storage setting, where related images retrieved from an existing database serve as decoder-only SI.
    In both settings, the encoder accesses only $X$, while the decoder reconstructs $\hat{X}$ from the transmitted representation $T$ and SI $Y$.}
    
    \label{fig:applications}
\end{figure}

Fig.~\ref{fig:applications} illustrates practical applications of asymmetric distributed image compression (DIC), where the target image $X$ is independently encoded and correlated side information (SI) $Y$ is available only at the decoder.

\paragraph{Multi-camera surveillance and distributed sensing.}
As shown in Fig.~\ref{fig:applications}(a), this setting applies to multi-camera surveillance, autonomous driving, and multi-view 3D perception. A central server or onboard processing unit already receive and cache a high-quality reference view from one camera. Other bandwidth-constrained cameras independently encode and transmit their target views. The decoder then exploits the cached reference to reconstruct each target without requiring communication between camera encoders. Such systems naturally provide correlated views with spatial disparities and occlusions, motivating SI-assisted reconstruction.

\paragraph{Distributed cloud image storage.}
Fig.~\ref{fig:applications}(b) illustrates a potential extension to distributed cloud image storage \citep{cloud1,cloud2}. A user independently compresses and uploads an image, while the cloud retrieves related images from its existing database as SI to assist reconstruction. This setting extends DIC beyond paired camera views to images captured by different users, devices, and viewpoints. Furthermore, correlations among images already stored in the cloud could be exploited to recompress archived images and further reduce storage costs. Since these images may exhibit substantial appearance and geometric differences, effective reference retrieval and robust utilization of SI remain important directions for future research.

Our experiments on KITTI Stereo, Cityscapes, and InStereo2K evaluate this asymmetric DIC setting using real stereo image pairs from outdoor driving, urban environments, and indoor scenes. In each pair, the target image is independently encoded, while the reference is available exclusively at the decoder. These experiments examine the effectiveness of SI-assisted reconstruction across diverse scene structures, viewpoint differences, and occlusions.

\subsection{Additional Perceptual Metrics}

Fig.~\ref{fig:appendix_perception} reports the remaining perceptual metrics
used in our evaluation. CRDIC achieves consistently low DISTS and KID across the three datasets, showing that the perceptual gains observed with LPIPS and FID also extend to complementary full-reference and distribution-level measures. The NIQE results are less uniform: CRDIC remains competitive on KITTI Stereo and Cityscapes, while several baselines obtain lower values on InStereo2K. Since NIQE evaluates no-reference natural-image statistics without access to the paired target, this difference is compatible with methods whose generative priors favor such statistics, even when their paired perceptual similarity is weaker.


\subsection{Additional Qualitative Comparisons}
Fig.~\ref{fig:appendix_qualitative} provides additional qualitative comparisons
across the three datasets. Distortion-oriented methods tend to smooth fine
structures and object boundaries at low bitrates, while the generative
baselines recover richer local appearance but can introduce details that
deviate from the paired target. CRDIC preserves the structures supported by
the transmitted representation and SI while recovering finer local details,
which is also reflected by its PSNR and LPIPS values. These examples are
consistent with the residual decomposition: deterministic reconstruction
recovers the SI-supported content, while stochastic restoration is confined
to the residual left after joint decoding.

\newcommand{\suppqualcell}[2]{%
  \begin{minipage}{0.162\textwidth}
    \centering
    \includegraphics[width=\linewidth]{#1/#2_display.png}
  \end{minipage}%
}

\begin{figure}[h]
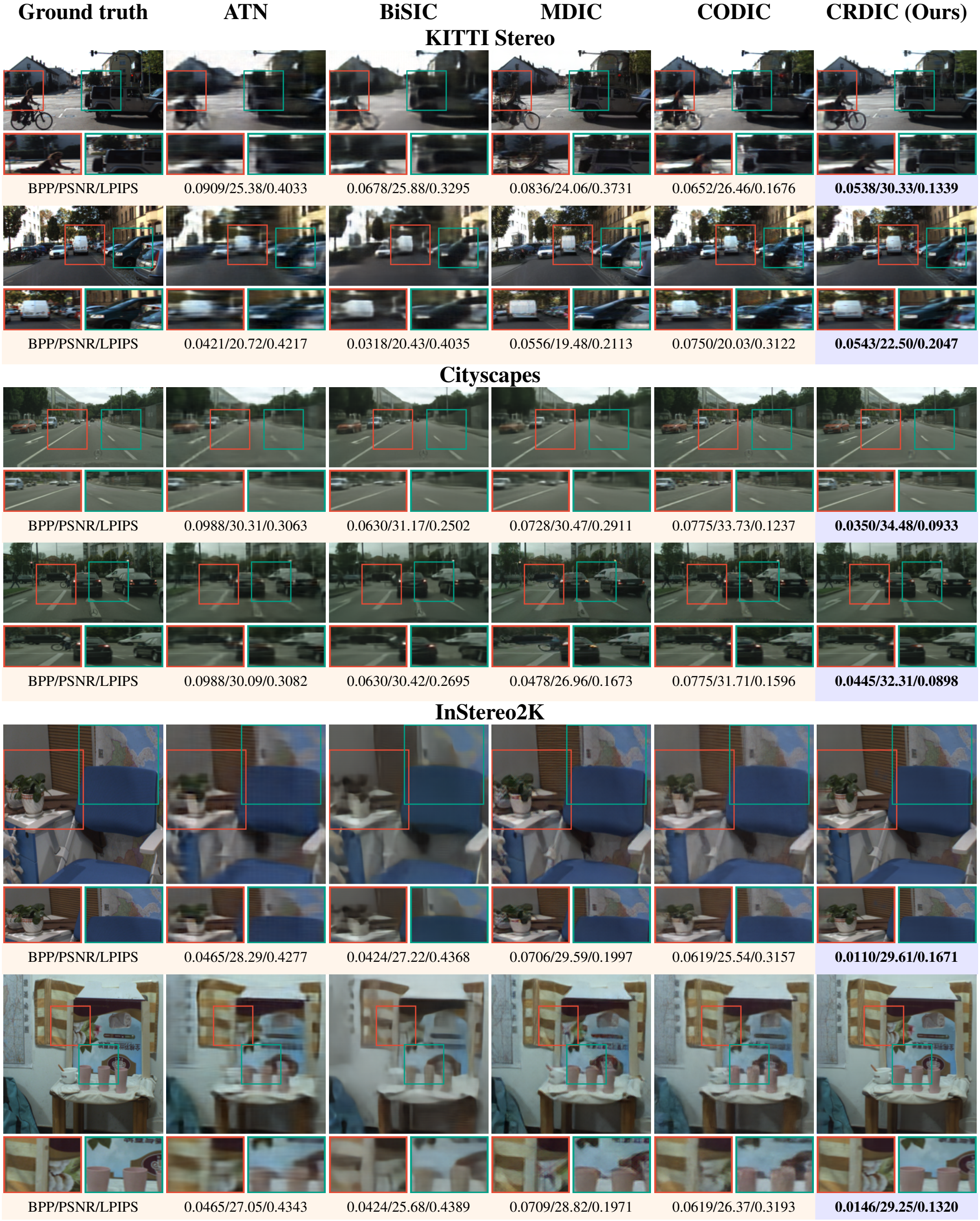

    \centering
    \setlength{\tabcolsep}{0.7pt}
    \renewcommand{\arraystretch}{0.96}
    \def\suppkittia{figure_new/supplement/qualitative/kitti_matched_0042}
    \def\suppkittib{figure_new/supplement/qualitative/kitti_matched_0006}
    \def\suppcitya{figure_new/supplement/qualitative/city_matched_1006}
    \def\suppcityb{figure_new/supplement/qualitative/city_matched_1516}
    \def\suppinstereoa{figure_new/supplement/qualitative/instereo_matched_0012}
    \def\suppinstereob{figure_new/supplement/qualitative/instereo_matched_0022}
    \begin{tabular}{@{}*{6}{C{0.162\textwidth}}@{}}
    {\footnotesize\bfseries Ground truth} & {\footnotesize\bfseries ATN} &
    {\footnotesize\bfseries BiSIC} & {\footnotesize\bfseries MDIC} &
    {\footnotesize\bfseries CODIC} & {\footnotesize\bfseries CRDIC (Ours)} \\
    \multicolumn{6}{c}{\footnotesize\bfseries KITTI Stereo}\\[-1pt]
    \suppqualcell{\suppkittia}{gt} & \suppqualcell{\suppkittia}{atn} &
    \suppqualcell{\suppkittia}{bisic} & \suppqualcell{\suppkittia}{mdic} &
    \suppqualcell{\suppkittia}{codic} & \suppqualcell{\suppkittia}{udic} \\[2pt]
    \rowcolor{orange!8}\tiny BPP/PSNR/LPIPS &
    \tiny 0.0909/25.38/0.4033 & \tiny 0.0678/25.88/0.3295 &
    \tiny 0.0836/24.06/0.3731 & \tiny 0.0652/26.46/0.1676 &
    \cellcolor{blue!10}\tiny\bfseries 0.0538/30.33/0.1339 \\[2pt]
    \suppqualcell{\suppkittib}{gt} & \suppqualcell{\suppkittib}{atn} &
    \suppqualcell{\suppkittib}{bisic} & \suppqualcell{\suppkittib}{mdic} &
    \suppqualcell{\suppkittib}{codic} & \suppqualcell{\suppkittib}{udic} \\[3pt]
    \rowcolor{orange!8}\tiny BPP/PSNR/LPIPS &
    \tiny 0.0421/20.72/0.4217 & \tiny 0.0318/20.43/0.4035 &
    \tiny 0.0556/19.48/0.2113 & \tiny 0.0750/20.03/0.3122 &
    \cellcolor{blue!10}\tiny\bfseries 0.0543/22.50/0.2047 \\[3pt]
    \multicolumn{6}{c}{\footnotesize\bfseries Cityscapes}\\[-1pt]
    \suppqualcell{\suppcitya}{gt} & \suppqualcell{\suppcitya}{atn} &
    \suppqualcell{\suppcitya}{bisic} & \suppqualcell{\suppcitya}{mdic} &
    \suppqualcell{\suppcitya}{codic} & \suppqualcell{\suppcitya}{udic} \\[2pt]
    \rowcolor{orange!8}\tiny BPP/PSNR/LPIPS &
    \tiny 0.0988/30.31/0.3063 & \tiny 0.0630/31.17/0.2502 &
    \tiny 0.0728/30.47/0.2911 & \tiny 0.0775/33.73/0.1237 &
    \cellcolor{blue!10}\tiny\bfseries 0.0350/34.48/0.0933 \\[2pt]
    \suppqualcell{\suppcityb}{gt} & \suppqualcell{\suppcityb}{atn} &
    \suppqualcell{\suppcityb}{bisic} & \suppqualcell{\suppcityb}{mdic} &
    \suppqualcell{\suppcityb}{codic} & \suppqualcell{\suppcityb}{udic} \\[3pt]
    \rowcolor{orange!8}\tiny BPP/PSNR/LPIPS &
    \tiny 0.0988/30.09/0.3082 & \tiny 0.0630/30.42/0.2695 &
    \tiny 0.0478/26.96/0.1673 & \tiny 0.0775/31.71/0.1596 &
    \cellcolor{blue!10}\tiny\bfseries 0.0445/32.31/0.0898 \\[3pt]
    \multicolumn{6}{c}{\footnotesize\bfseries InStereo2K}\\[-1pt]
    \suppqualcell{\suppinstereoa}{gt} & \suppqualcell{\suppinstereoa}{atn} &
    \suppqualcell{\suppinstereoa}{bisic} & \suppqualcell{\suppinstereoa}{mdic} &
    \suppqualcell{\suppinstereoa}{codic} & \suppqualcell{\suppinstereoa}{udic} \\[2pt]
    \rowcolor{orange!8}\tiny BPP/PSNR/LPIPS &
    \tiny 0.0465/28.29/0.4277 & \tiny 0.0424/27.22/0.4368 &
    \tiny 0.0706/29.59/0.1997 & \tiny 0.0619/25.54/0.3157 &
    \cellcolor{blue!10}\tiny\bfseries 0.0110/29.61/0.1671 \\[2pt]
    \suppqualcell{\suppinstereob}{gt} & \suppqualcell{\suppinstereob}{atn} &
    \suppqualcell{\suppinstereob}{bisic} & \suppqualcell{\suppinstereob}{mdic} &
    \suppqualcell{\suppinstereob}{codic} & \suppqualcell{\suppinstereob}{udic}
    \\
    \rowcolor{orange!8}\tiny BPP/PSNR/LPIPS &
    \tiny 0.0465/27.05/0.4343 & \tiny 0.0424/25.68/0.4389 &
    \tiny 0.0709/28.82/0.1971 & \tiny 0.0619/26.37/0.3193 &
    \cellcolor{blue!10}\tiny\bfseries 0.0146/29.25/0.1320
    \end{tabular}
    \caption{
    Additional qualitative comparisons on KITTI Stereo, Cityscapes, and
    InStereo2K. Enlarged regions highlight local structures and reconstruction details. BPP, PSNR, and LPIPS are reported below each reconstruction.
    }
    \label{fig:appendix_qualitative}
\end{figure}

\end{document}

%% file: math_commands.tex
\usepackage{amsmath,amsfonts,bm}

\def\eqref#1{equation~\ref{#1}}

\def\1{\bm{1}}

\DeclareMathAlphabet{\mathsfit}{\encodingdefault}{\sfdefault}{m}{sl}
\SetMathAlphabet{\mathsfit}{bold}{\encodingdefault}{\sfdefault}{bx}{n}

